\documentclass{article}
\usepackage[final,nonatbib]{neurips_2026}
\usepackage{etoolbox}
\makeatletter
\renewcommand{\@notice}{}
\makeatother

\usepackage{bm} 
\usepackage{siunitx}
\robustify\bfseries
\usepackage{booktabs}
\usepackage{tikz}
\usetikzlibrary{arrows.meta,calc,backgrounds,fit}
\usepackage{amsmath}
\usepackage{amssymb}
\usepackage{float}
\usepackage{tabularx}
\usepackage[hidelinks]{hyperref}
\usepackage[capitalize,nameinlink]{cleveref}
\crefname{equation}{}{}
\Crefname{equation}{Equation}{Equations}
\usepackage{pgfplots} 
\usepgfplotslibrary{groupplots}
\pgfplotsset{compat=1.18}
\usepackage{xcolor}
\usepackage{graphicx}
\usepackage{tabularray}
\usepackage{dsfont}
\usepackage{adjustbox}
\definecolor{SAC}{HTML}{1F5FAD}
\definecolor{MAC}{HTML}{C9611B}
\usepackage{enumitem}

\usepackage[
    backend=bibtex,
    style=ieee,
    natbib=true
]{biblatex}
\definecolor{OwnC}{HTML}{1F5FAD}
\definecolor{PairC}{HTML}{6B3FA0}
\definecolor{ShapeC}{HTML}{C9611B}
\definecolor{FlagC}{HTML}{5F6670}
\NewDocumentCommand\grp{mm}{\rotatebox{90}{\textcolor{#1!80!black}{\textbf{#2}}}}

\title{PARSEC: An Agentic Harness for Air Traffic Control}
\author{
\textbf{Arsyi Aziz, Seokbin Yoon, Alex Zongo, Iman Sharifi, Aarifah Ullah, Peng Wei} \\
The George Washington University, Washington, DC, USA \\
\texttt{\{arsyia, seokbin.yoon, a.zongo, i.sharifi, aarifahullah, pwei\}@gwu.edu}
}
\begin{document}

\maketitle

\begin{abstract}

We envision automated air traffic control as a system of complementary components that together enable aircraft to safely navigate and coordinate through shared airspace. In this submission to the 2026 BlueSky Gym competition, we present a preliminary design for such a system and evaluate it in two 2D environments: a single-agent (SA) setting with only one cooperative aircraft and a multi-agent (MA) setting in which all aircraft cooperate. Our proposal centers on a harness that defines how the reinforcement learning (RL) agent observes the airspace, proposes trajectories, and evaluates them against aircraft separation requirements and no-fly zone (NFZ) boundaries. The harness integrates a router, an analytical probing mechanism, and a coordination system to implement our safe RL method. We solve both environments for seed 42, achieving clean flight rates of \textbf{89.20\% in SA} and \textbf{99.51\% in MA}. In SA, our model records an average inter-aircraft intrusion duration of 4.8 seconds, an average NFZ infringement duration of 0.2 seconds, and a flight time of 1,037 seconds. In MA, the corresponding values are 0.0 seconds, 0.3 seconds, and 954 seconds.
\end{abstract}

\section{Introduction}
\label{sec:intro}
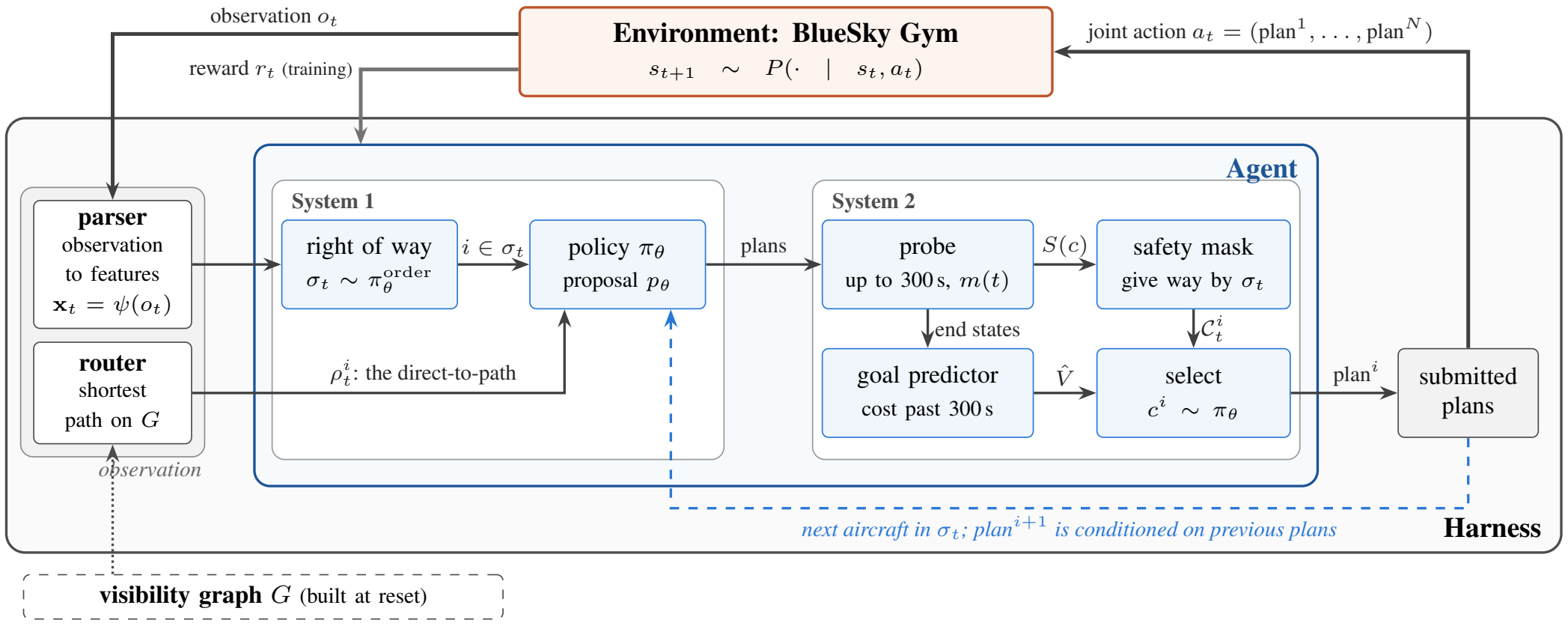
\begin{figure*}[h]
\centering
\resizebox{\linewidth}{!}{\pgfdeclarelayer{bottom}
\pgfsetlayers{bottom,background,main}
\begin{tikzpicture}[
  x=1cm, y=1cm,
  font=\footnotesize,
  >={Stealth[length=2mm]},
  blk/.style={draw=black!70, rounded corners=2pt, fill=white, align=center, inner sep=4pt,
              text width=17mm, minimum height=10mm},
  key/.style={blk, draw=mdpblue, fill=mdpblue!7},
  sys/.style={draw=black!40, rounded corners=4pt, fill=white},
  systitle/.style={font=\scriptsize\bfseries, text=black!70, anchor=north west},
  tag/.style={font=\scriptsize\itshape, text=black!60, align=center},
  flow/.style={->, thick, black!75},
  sym/.style={font=\scriptsize, text=black!85, inner sep=2pt},
]
  \definecolor{mdpblue}{HTML}{2A78D6}
  \definecolor{mdporange}{HTML}{EB6834}

  \begin{pgfonlayer}{bottom}
    \draw[black!70, thick, rounded corners=6pt, fill=black!2] (0,-0.25) rectangle (17.55,4.65);
    \draw[mdpblue!70!black, thick, rounded corners=5pt, fill=mdpblue!4] (2.8,0.5) rectangle (14.8,4.35);
  \end{pgfonlayer}
  \begin{scope}[on background layer]
    \draw[sys] (3.0,0.8) rectangle (8.1,3.95);
    \draw[sys] (9.1,0.8) rectangle (14.6,3.95);
  \end{scope}
  \node[font=\small\bfseries, anchor=south east] at (17.45,-0.2) {Harness};
  \node[font=\small\bfseries, text=mdpblue!70!black, anchor=north east] at (14.7,4.32) {Agent};
  \node[systitle] at (3.1,3.93) {System 1};
  \node[systitle] at (9.2,3.93) {System 2};

  \node[blk, text width=15mm] (parse)  at (1.2,3.0)  {\textbf{parser}\\[-1pt]{\scriptsize observation to features $\mathbf{x}_t = \psi(o_t)$}};
  \node[blk, text width=15mm] (router) at (1.2,1.55) {\textbf{router}\\[-1pt]{\scriptsize shortest path on $G$}};
  \begin{scope}[on background layer]
    \node[draw=black!45, rounded corners=4pt, fill=black!5, inner sep=4pt, fit=(parse)(router),
          label={[tag, anchor=north east, inner sep=1pt]south east:observation}] (obsproc) {};
  \end{scope}

  \node[key] (order)  at (4.1,3.0) {right of way\\[1pt]{\scriptsize $\sigma_t \sim \pi_\theta^{\mathrm{order}}$}};
  \node[key] (policy) at (6.9,3.0) {policy $\pi_\theta$\\[1pt]{\scriptsize proposal $p_\theta$}};

  \node[key, text width=21mm] (probe)  at (10.4,3.0)  {probe\\[1pt]{\scriptsize up to 300\,s, $m(t)$}};
  \node[key, text width=19mm] (safety) at (13.4,3.0)  {safety mask\\[1pt]{\scriptsize give way by $\sigma_t$}};
  \node[key, text width=21mm] (vhat)   at (10.4,1.55) {goal predictor\\[1pt]{\scriptsize cost past 300\,s}};
  \node[key, text width=19mm] (select) at (13.4,1.55) {select\\[1pt]{\scriptsize $c^i \sim \pi_\theta$}};

  \node[blk, fill=black!5, text width=13mm] (plans) at (16.5,1.55) {submitted\\plans};

  \draw[flow] (parse) -- (order);
  \draw[flow] (order) -- node[sym, above] {$i \in \sigma_t$} (policy);
  \draw[flow] (router.east) -- node[sym, above, pos=0.62] {$\rho_t^i$: the direct-to-path} (6.3,1.55) -- (6.3,0 |- policy.south);
  \draw[flow] (policy) -- node[sym, above] {plans} (probe);
  \draw[flow] (probe) -- node[sym, above] {$S(c)$} (safety);
  \draw[flow] (probe) -- node[sym, right] {end states} (vhat);
  \draw[flow] (safety) -- node[sym, right] {$\mathcal{C}_t^i$} (select);
  \draw[flow] (vhat) -- node[sym, above] {$\hat V$} (select);
  \draw[flow] (select) -- node[sym, above, pos=0.62] {plan$^i$} (plans);
  \draw[flow, dashed, mdpblue] (plans.south) -- (16.5,0.25) -- (7.5,0.25) -- (7.5,0 |- policy.south);
  \node[tag, text=mdpblue, anchor=north, inner sep=1pt] at (12.0,0.2) {next aircraft in $\sigma_t$; plan$^{i+1}$ is conditioned on previous plans};

  \node[blk, thick, text width=58mm, minimum height=10mm, inner sep=3pt, fill=mdporange!8, draw=mdporange!80!black] (env)
       at (8.8,5.4)
       {\small\textbf{Environment: BlueSky Gym}\\[1pt]{\scriptsize $s_{t+1} \sim P(\cdot \mid s_t, a_t)$}};
  \draw[flow, very thick] ($(env.west)+(0,0.2)$) -| node[sym, pos=0.3, above] {observation $o_t$} (parse.north);
  \draw[flow, very thick, black!55] ($(env.west)+(0,-0.2)$) -| node[sym, pos=0.5, anchor=east] {reward $r_t$ {\tiny(training)}} (4.0,4.35);
  \draw[flow, very thick] (plans.north) |- node[sym, pos=0.75, above]
       {joint action $a_t = (\text{plan}^1, \dots, \text{plan}^N)$} (env.east);

  \node[blk, dashed, fill=white, text width=52mm, minimum height=5mm, inner sep=3pt] (graph) at (2.9,-0.75)
       {\textbf{visibility graph $G$} {\scriptsize (built at reset)}};
  \draw[->, thick, densely dotted, black!70] (1.2,0 |- graph.north) -- (1.2,0 |- router.south);
\end{tikzpicture}}
\caption{One PARSEC decision cycle. System 1 orders the aircraft
and proposes candidate plans; System 2 probes them over 300\,s
and selects one. Each selected plan conditions the next aircraft;
all plans are submitted as a joint action.}
\label{fig:cycle}
\end{figure*}

Effective air traffic control requires aircraft to reach their destinations safely and efficiently while sharing constrained airspace. Sector boundaries and no-fly zones restrict the routes available to each aircraft, while surrounding traffic makes collision avoidance a collective concern. The 2026 TU Delft BlueSky Gym competition explores these challenges through air traffic control environments where aircraft navigate a two-dimensional sector with randomly generated boundaries and no-fly zones.

This report presents our solution to the challenge, which we call PARSEC: \textbf{P}robes \textbf{a}nd \textbf{R}outing for \textbf{S}ituation-aware \textbf{E}xecution and \textbf{C}ontrol. PARSEC draws inspiration from research in agentic AI, particularly the use of agent harnesses to structure how agents observe and interact with their environment while constraining their actions to safe action sets~\cite{yao2022react, alshiekh2018safe}. It is based on a ``\textit{propose, evaluate, then act}'' paradigm in which a transformer policy proposes candidate maneuver plans, an analytical probe forecasts each plan against traffic and restricted areas, and a safety mask filters unsafe candidates before the remaining plans are scored and a plan is selected to be executed.

\section{Environmental Design}
\label{sec:task}

The competition considers two main evaluation environments: single-agent (SA) and multi-agent (MA), each containing 10 aircraft. In both environments, the aircraft controlled by the policy must safely reach their goals while (i) avoiding collisions with other aircraft, (ii) remaining within the sector boundaries, and (iii) keeping clear of a two-dimensional polygonal no-fly zone. In SA, the policy controls only 1 of the 10 aircraft, whereas in MA, it controls all 10. To bridge these two settings, we also introduce an intermediate environment, Multi-Agent with Uncontrolled agents (MAU), in which the policy controls between 2 and 9 aircraft. This section describes our MDP.


\subsection{Observations}

We categorize an agent’s observations into three main categories: \textit{Ownship} features, \textit{Pair} features, and \textit{Shape} features. Ownship features describe information about the agent’s route, position, speed, and time-related state. Pair features describe relative information between the agent and other aircraft. Shape features describe each relevant shape, including no-fly-zones (NFZs) and sector boundaries, and their spatial relationship to the agent. Table~\ref{tab:obs} summarizes these categories and their components.

\begin{table}[htbp]
\centering
\caption{The summarized observations of agents in the BlueSky Gym environments. $A$: number of agents; $S$: number of shapes; $E:$ number of edges.}
\label{tab:obs}
\small
\begin{tblr}{
  width   = \columnwidth,
  colspec = {Q[c,m] Q[l,h] Q[c,h] Q[r,h] X[l,h]},
  colsep  = 3pt,
  rowsep  = 2pt,
  row{1}  = {font=\bfseries},
  cell{2}{1} = {bg=OwnC!15},
  cell{6}{1} = {bg=FlagC!15},
  cell{7}{1} = {bg=PairC!15},
  cell{9}{1} = {bg=ShapeC!18},
  hline{1,Z} = {-}{wd=0.8pt},
  hline{2}   = {-}{wd=0.5pt},
  hline{6,7,9} = {-}{wd=0.4pt},
  hline{3-5,8,10} = {2-Z}{wd=0.3pt, fg=black!30, dash=dashed},
}
\SetCell[c=2]{l} Field & & Shape & Feat. & Content \\
\SetCell[r=4]{c,m}\grp{OwnC}{Own}
  & route & $A$ & 14 &
  goal distance, goal bearing relative to track and to the selected heading;
  heading mode, holding direction, cleared heading relative to the goal,
  when the plan's first leg ends; the route around the restricted areas:
  clean, detour, next leg's bearing \\
  & position & $A$ & 4 & position in the sector frame, track \\
  & speed & $A$ & 5 &
  calibrated and ground speed within the speed envelope, autopilot heading
  and speed errors, selected speed off nominal \\
  & time & $A$ & 1 & time left in the episode \\
  & controlled & $A$ & 1 &
  controlled or uncontrolled \\
\SetCell[r=2]{c,m}\grp{PairC}{Pair}
  & pair & $A \times A$ & 6 &
  relative position and velocity in the aircraft's track frame, distance,
  in loss of separation \\
  & pair\_plan & $A \times A$ & 5 &
  along the two aircraft's announced plans: distance and time of closest
  approach, time to loss of separation, position at closest approach \\
\SetCell[r=2]{c,m}\grp{ShapeC}{Shape}
  & shape\_rel & $A \times S$ & 5 &
  signed clearance to the shape (two scales), bearing of its closest point
  relative to track, inside (unsafe) \\
  & edges & $S \times E$ & 7 & edge endpoints, outward normal, length \\
\end{tblr}
\end{table}

\subsection{Actions}
At every 10 seconds, each controlled aircraft produces a maneuver plan for the next 300 s. This maneuver plan consists of up to two legs. Leg 1 begins immediately and specifies a heading and speed. It remains active until the selected switch time $b$. If $b$ is zero, Leg 1 is followed for the entire 300 s horizon and no second leg is used. Otherwise, Leg 2 begins at the selected switch time and specifies a new heading and speed for the remainder of the horizon.

For each leg, the aircraft can keep its cleared heading, fly directly toward its goal, enter a left or right holding orbit, or turn between $1^\circ$ and $180^\circ$ in either left or right directions. It can also keep its current speed, resume its nominal speed, or adjust its speed by up to $20$kt in either direction while remaining within its speed envelope. Selecting keep for both heading and speed invokes flying directly toward the goal at the prevailing maneuver plan. 

Together, the 364 heading choices and 42 speed choices produce 15,288 possible commands for each leg. Including the 29 possible nonzero switch times and the optional second leg, each controlled aircraft chooses among $|\mathcal{A}| = |\mathcal{H}||\mathcal{V}| + 29(|\mathcal{H}||\mathcal{V}|)^2 \approx 6.8 \times 10^9$ possible maneuver plans.

\subsection{Efficient Direct-to-Goal Routing}
\label{sec:routing}
We can quickly find the shortest route to a waypoint by exploiting the static, two-dimensional structure of the environments. This structure allows us to preconstruct a visibility graph \(G\), whose edges connect mutually visible polygon vertices~\cite{lozanoPerez1979}, and run Dijkstra's algorithm~\cite{dijkstra1959} on \(G\). This enables \emph{direct-to-goal} routing as an action component within each flight-plan leg without requiring an expensive path-planning search at every decision step.

\subsection{Rewards}
At each decision step ($\Delta t=10$\,s), each controlled aircraft receives
\begin{equation}
\mathbf r = -\Biggl(
\frac{T_{\mathrm{LoS}}}{\Delta t},
  \frac{T_{\mathrm{NFZ}}}{\Delta t},
  \frac{T_{\mathrm{exit}}}{\Delta t},
  N_{\mathrm{ev}}, 1-\frac{\eta_{\mathrm{start}}-\eta_{\mathrm{end}}}{\Delta t},
  \mathds{1}_{\mathrm{timeout}},
  \mathds{1}_{\mathrm{call}}
\Biggr).
\end{equation}
The first three terms measure the fraction of the step spent in loss of
separation, inside a no-fly zone, and outside the sector, respectively.
The remaining terms penalize new violations, delay, timeout, and non-keep
clearances. Here, $\eta$ is the estimated time to the goal's capture radius
on a direct path at maximum ground speed. The scalar reward is
$r=\mathbf w^\top\mathbf r$, with $\mathbf w=(100,100,100,1000,1,500,2)$.

During training, we use undiscounted returns ($\gamma=1$) to weight all
outcomes equally over each flight's finite horizon. Additionally, we use potential-based shaping~\cite{ng1999policy}, $r' = r + \Phi(s') - \Phi(s)$, where $\Phi$ is the negative of the probe's predicted penalty for the current plan, to credit a maneuver as soon as it is issued.  In multi-agent environments, each aircraft also shares penalties within its encounter group $\mathcal G_t(i)$. A set of controlled aircraft are considered to be in the same group if their announced plans bring them within $5$\,NM plus the forecast-error margin over the next
$300$\,s. The resulting reward vector is therefore
\begin{equation}
  \tilde{\mathbf r}_{i,t}
  = \mathbf r'_{i,t}
  + \sum_{j\in\mathcal G_t(i)\setminus\{i\}} \mathbf M\,\hat{\mathbf r}_{j,t},
\end{equation}
where $\mathbf M$ omits workload so that each aircraft pays only for its own clearances.

\section{PARSEC: Propose, Evaluate, Act}
\begin{figure}[t]
\centering
\resizebox{\linewidth}{!}{\input{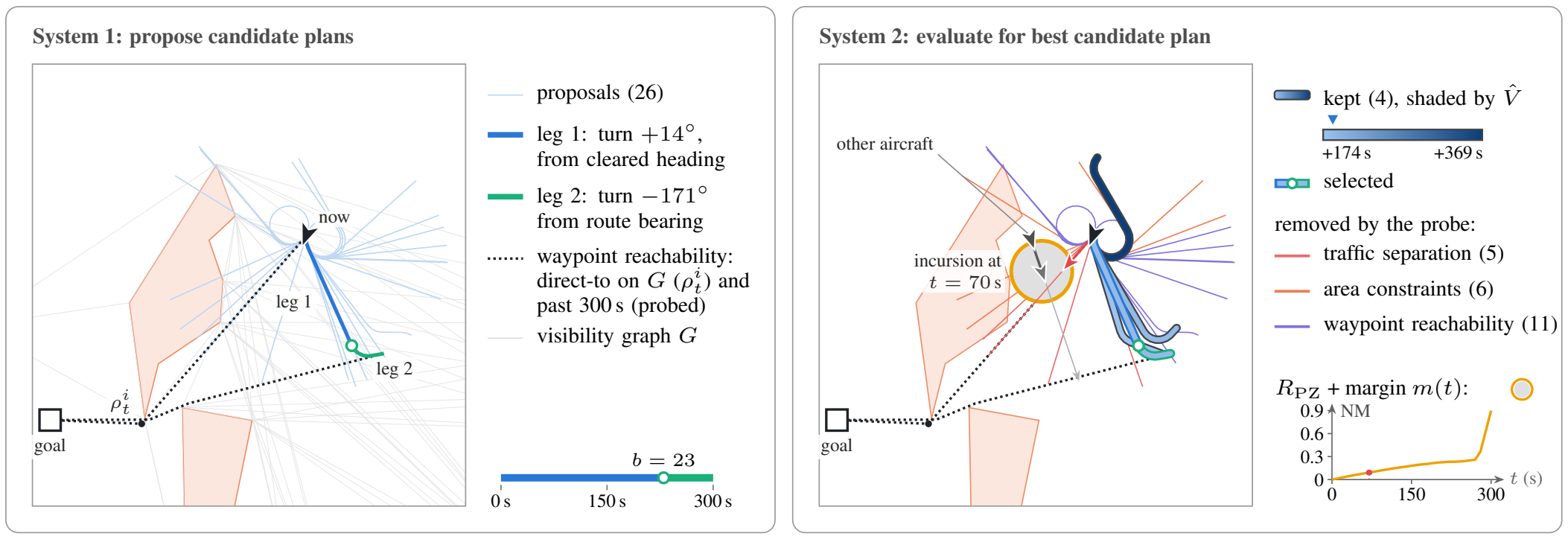}}
\caption{Candidate plan generation and selection for one aircraft.
Left: System~1 proposes a set of maneuver plans.
Right: System~2 probes each plan and discards those with forecasted
violations, adjusted by a learned margin. It ranks the remaining
plans by their estimated cost $\hat{V}$ and selects the best plan.}
\label{fig:mdp_example}
\end{figure}

PARSEC implements \emph{propose, evaluate, then act} through two systems that generate and select actions (Fig.~\ref{fig:cycle}, Fig.~\ref{fig:mdp_example}; App.~\ref{app:parsec-architecture}).


\subsection{Decision Cycle}
The decision cycle begins with \emph{System~1}, which serves as the proposal mechanism. Specifically, an RL policy (\S\ref{sec:s1}) first orders the controlled aircraft (\S\ref{sec:order}) and then, following that order, samples candidate maneuver plans for each aircraft via the Gumbel-Max trick~\cite{danihelka2022policy}. \emph{System~2} subsequently evaluates each candidate using an analytical probe (App.~\ref{sec:probe}) over a 300\,s horizon and applies a safety mask (\S\ref{sec:mask}) to prune the candidates. Candidates that fail the mask are discarded, whereas the remaining candidates are scored (\S\ref{sec:scorer}). A plan is then selected from the remaining scored candidates according to the sampling strategy. Once a plan is selected for an agent, it conditions the proposals generated for the next controlled aircraft (\S\ref{sec:condition}), and the same process repeats until a plan has been selected for each aircraft. Finally, the complete set of selected plans is submitted as a joint action for execution in the environment.

\subsection{System 1: Proposal Policy}
\label{sec:s1}
The policy is parameterized by an encoder-decoder transformer network (see Fig.~\ref{fig:network-architecture}) adapted from the MAIFormer architecture~\cite{yoon2026multi}. This architecture comprises three components: a tokenizer, a stack of two attention blocks that produces aircraft embeddings $h_i$, and a decoder that generates candidate maneuver plans and evaluates probed maneuver plans. In addition, we use a separate critic network based on the same architecture.

\paragraph{Tokenizer.}
The tokenizer processes parsed observations of the environment into a set of tokens. As described in Table~\ref{tab:obs}, this includes: (1) four tokens representing the ownship state, one per feature group (route, position, speed, time), each embedded by its own MLP; (2) a token for each shape, formed by pooling the shape's edge embeddings with a learned query and adding the aircraft's relation to that shape (clearance, bearing, inside); and (3) a learned agent token that distinguishes controlled from uncontrolled aircraft.

\paragraph{Attention Blocks.}
After tokenization, the tokens are then processed through each attention block sequentially, containing (1) masked multivariate attention (MMA), which attends among the ownship tokens, and (2) agent attention (AA) between the aircraft's agent tokens, and at the end produce an aircraft embedding $h_i$.

\paragraph{Decoder (Ordering).} 
\label{sec:order}
The decoder then parses $h_i$ into a concrete plan for each agent through an autoregressive process that first (i) \textit{determines the order in which the agents are decoded}, (ii) decodes candidate plans for each agent, and (iii) samples a safe plan from the set of probed safe actions. 

An order head in the neural network uses $h_i$ to assign each controlled aircraft a right-of-way score. Specifically, we define the score as
\begin{equation}
s_i = -\beta\,\tilde{\sigma}_i + f_\theta(h_i, c_i),
\end{equation}
where $\tilde{\sigma}_i$ is the normalized spare time of aircraft $i$, defined as the time remaining in the episode minus its earliest possible arrival time. The coefficient $\beta$ is learned and initialized to 100, while $f_\theta$ is a learned correction, initialized to zero, that is computed from $h_i$ and an attention vector $c_i$ over the other aircraft in its encounter group. The order $\sigma = (\sigma_1,\dots,\sigma_n)$ of the $n$ aircraft follows a Plackett--Luce distribution~\cite{plackett1975analysis, luce1959individual} over these scores:
\begin{equation}
P(\sigma \mid s) = \prod_{k=1}^{n} \frac{\exp(s_{\sigma_k})}{\sum_{m=k}^{n}\exp(s_{\sigma_m})}.
\end{equation}
To sample a decoding order from $P(\sigma \mid s)$, we add independent $\mathrm{Gumbel}(0,1)$ noise~\cite{danihelka2022policy} to each score and sort the aircraft in descending order of the perturbed scores. For greedy decoding, we sort the aircraft in descending order of the original scores. 

\paragraph{Decoder (Conditioning and Proposal).} \label{sec:condition}
The agents then select their plans following the sampled order. Through the two decoder layers, each deciding aircraft attends to the plans already selected by higher-ordered aircraft, and produces an updated aircraft encoding $h'_i$. Given $h'_i$, the proposal heads define an autoregressive distribution over plans:
\begin{equation}
\pi(a \mid h'_i) ={} \pi(\psi \mid h'_i)\,\pi(v \mid \psi, h'_i)\,\pi(b \mid \psi, v, h'_i)
\times \pi(\psi_2, v_2 \mid \psi, v, b, h'_i)^{\mathds{1}[b>0]}.
\end{equation}
The first factor gives the distribution over the initial heading action \(\psi\). The second conditions the speed \(v\) on \(\psi\), and the third conditions the switch time \(b\) on both \(\psi\) and \(v\). When \(b>0\), the fourth factor gives the joint distribution over the second-leg heading and speed \((\psi_2,v_2)\) conditioned on \((\psi,v,b)\).

To compute the first factor, the decoder assigns logits to the non-turn actions (\emph{keep}, \emph{direct}, \emph{hold left}, and \emph{hold right})
and to turns by $\delta \in \{\pm1^\circ,\dots,\pm180^\circ\}$. It shares
parameters across the 360 candidate turn angles by expressing each turn
logit as a common baseline plus a weighted sum of four von Mises basis
functions,
\begin{equation}
  \ell(\delta) = c + \sum_{j=1}^{4} a_j
  \exp\!\left[
    \kappa_j \left(
      \cos\!\left(\tfrac{\pi}{180}(\delta-\mu_j)\right) - 1
    \right)
  \right],
\end{equation}
where $c$ is the shared baseline and each basis function has center $\mu_j$,
amplitude $a_j$, and concentration $\kappa_j \ge 1$. Together, the turn
and non-turn logits define the heading distribution $\pi(\psi \mid h'_i)$. 

The remaining factors are distributions conditioned on the prior choices by adding their embeddings to $h'_i$. For speed $v$, \emph{keep} and \emph{resume} (return to cruise speed) have separate logits, while nine Gaussian basis functions over $[-20,20]$\,kt parameterize the logits for steps of $\{\pm1,\ldots,\pm20\}$\,kt. For switch time $b$, \emph{held} retains the first leg throughout the horizon, while twelve Gaussian basis functions parameterize the logits for $b\in\{10,20,\ldots,290\}$\,s. When $b>0$, a separate heading head conditioned on $(\psi,v,b)$ predicts
individual logits for \emph{keep}, \emph{direct}, \emph{hold left}, and \emph{hold right}, and represents the turn logits  with a shared baseline $c$
and four von Mises basis functions. The second-leg speed $v_2$ is further conditioned on whether $\psi_2$ is a keep, direct, hold, or turn action. Infeasible choices are masked before softmax.

\subsection{System 2: Evaluation}
\label{sec:s2}
System~2 uses an analytical probe to forecast the outcome of each plan
proposed by System~1. It then applies a safety mask to identify eligible
plans and uses the maneuver scorer to select among them.

\paragraph{Probe.}
\label{sec:probe-main}
The probe simulates each candidate plan over a 300\,s horizon
(App.~\ref{sec:probe}). Other controlled aircraft are assumed to follow their announced
plans, and uncontrolled aircraft to follow their preprogrammed routes. For each
plan $a_k$, the probe returns the forecast trajectory, any predicted losses
of separation or restricted-area entries, and a probe score $J_k$.

At each decision, aircraft $i$ builds its candidate set $\mathcal{C}_i$
in three stages based on the availability of valid maneuvers:
\begin{enumerate}
  \item Probe a fixed maneuver set, which includes keep, the announced plan, direct-to,
        slowest speed, and the holds.
  \item Sample and probe maneuver plans in batches of 32 until at least
        one plan passes all four safety-mask tests (Sec.~\ref{sec:mask})
        or the budget of 320 probes is exhausted.
  \item If no plan has passed all four tests, probe a fixed sweep of up
        to 288 additional plans using the following combinations:
      \begin{itemize}
        \item \textbf{Turn:} Left or right by $15^\circ$ to $180^\circ$
              in $15^\circ$ increments.
        \item \textbf{Speed:} Current, minimum allowed, or maximum allowed.
        \item \textbf{Routing:} Hold the new heading for the full 300\,s
              or resume direct flight to the waypoint after 60, 120,
              or 180\,s.
      \end{itemize}
\end{enumerate}

\paragraph{Safety Mask.}
\label{sec:mask}
Let $\mathcal{Y}_i(\sigma)$ denote the aircraft with higher priority than
aircraft $i$ in the ordering $\sigma$. The mask evaluates four conditions for each probed
plan:
\begin{enumerate}
  \item \emph{Separation.} Throughout the probe horizon, aircraft $i$
        remains at least $R_{\mathrm{PZ}} + m(t)$ from every aircraft in
        $\mathcal{Y}_i(\sigma)$, where $R_{\mathrm{PZ}} = 5$\,NM is the
        separation minimum and $m(t)$ is a learned calibration margin.
  \item \emph{Sector and restricted areas.} The trajectory stays inside
        the sector and outside all restricted areas throughout the horizon.
  \item \emph{Announced plans.} The trajectory maintains a safe distance
        from the announced trajectories of aircraft that give way to $i$.
  \item \emph{Waypoint reachability.} From its forecast position at
        $t = 300$\,s, aircraft $i$ can reach its waypoint at cruise speed
        along a path that remains at least
        $R_{\mathrm{PZ}} + m(300\,\mathrm{s})$ from every aircraft in
        $\mathcal{Y}_i(\sigma)$.
\end{enumerate}

The mask evaluates the tiers in Table~\ref{tab:mask-tiers} in order. It stops at the first tier for which at least one candidate passes the required tests and retains all passing candidates that satisfy that
tier's filters.

\begin{table}[h]
\centering
\small
\caption{Safety-mask tiers. The mask uses the first tier whose tests
admit at least one plan, then filters the passing plans as shown.}
\label{tab:mask-tiers}
\begin{tblr}{
  width   = \linewidth,
  colspec = {Q[c,m] Q[c,m] X[l,m]},
  colsep  = 6pt,
  rowsep  = 2.5pt,
  row{1}        = {font=\bfseries},
  cell{2-5}{1}  = {bg=OwnC!15},
  cell{6-7}{1}  = {bg=ShapeC!15},
  hline{1,Z}    = {-}{wd=0.8pt},
  hline{2}      = {-}{wd=0.5pt},
  hline{6}      = {-}{wd=0.4pt},
  hline{3-5,7}  = {-}{wd=0.3pt, fg=black!30, dash=dashed},
}
Tier & Tests & Filter \\
1 & 1, 2, 3, 4 & None \\
2 & 1, 2, 3    & None \\
3 & 1, 2, 4    & None \\
4 & 1, 2       & None \\
5 & 2 & \textit{Separation.} Keep plans with the fewest new losses of
separation with \(\mathcal{Y}_i(\sigma)\). Among ties, keep all within
10 s of the shortest time in loss of separation. \\
6 & None & \textit{Area.} Keep plans with the fewest restricted-area
entries and sector exits. Among ties, keep all within 10 s of the
shortest time in restricted areas or outside the sector. Apply the
separation filter to remaining candidates. \\
\end{tblr}
\end{table}

Tiers~1--4 all require separation from higher-priority aircraft and compliance with sector and restricted-area boundaries. If no candidate meets both requirements, tiers~5 and~6 are evaluated.

\paragraph{Scorer and Maneuver Selection.}
\label{sec:scorer}
Let $\{a_1,\ldots,a_K\}$ be the maneuver plans retained by the mask.
When $K \geq 1$, the scorer assigns each plan a logit $\ell_k$ and
normalizes the logits to obtain the selection probabilities:
\begin{equation}
\begin{aligned}
  \ell_k &= \log \pi(a_k \mid h'_i) - \log q_k
             + v_k + \lambda\,g_\theta(a_k), \\
  P(k) &= \frac{\exp(\ell_k)}
                {\sum_{j=1}^{K} \exp(\ell_j)}.
\end{aligned}
\end{equation}
Here, $\log \pi(a_k \mid h'_i)$ is the policy log-probability of plan
$a_k$ given the aircraft encoding $h'_i$. The term $-\log q_k$ corrects
for candidate sampling without replacement. Under greedy decoding,
$q_k = 1$.

The probe contribution $v_k$ accounts for both the cost $J_k$ incurred during the simulated horizon and the estimated cost $\hat{V}_k$ beyond that horizon:
\begin{equation}
  v_k = \frac{J^\star - J_k - 0.5\,\hat{V}_k}{T},
  \qquad T = 60,
\end{equation}
where $J^\star$ is the best probe score. A lower probe cost $J_k$ or
a lower estimated future cost $\hat{V}_k$ increases the plan's logit.

The residual scorer $g_\theta$, weighted by $\lambda = 10$, uses both
probe outcomes and maneuver parameters. Its inputs include time in loss
of separation, time inside a restricted area, closest approach during
and beyond the probe horizon, delay, and lateness, as well as the
maneuver's heading, speed, and leg timing. Through cross-attention, it
also uses information from other probed plans and from aircraft
encountered along the candidate trajectory.

During training and in the submitted policy, the scorer samples an index
$k$ from $P$ and selects plan $a_k$. Under greedy decoding, it selects
$a_{k^\star}$ with $k^\star \in \arg\max_k P(k)$.

\subsection{Training Procedure}
\label{sec:train}
We train PARSEC with proximal policy optimization (PPO)~\cite{schulman2017proximal} in two stages. We first pretrain the policy on SA episodes and then fine-tune it on a balanced mix of SA, MA, and MAU episodes. During the second stage, we also calibrate a safety margin $m(t)$ to account for errors in the probe's forecasts.

\paragraph{Single-Agent Pretraining.} We first train the policy on SA episodes for 150 updates to learn single-aircraft navigation. Through this process, the policy achieves clean-flight rates of 89.2\% in SA and 99.36\% in MA under sampled decoding. Despite these results, we empirically found that directly fine-tuning the model from this checkpoint led to a lot of timeouts. To account for costs beyond the probe's 300\,s horizon, we train an end-state cost predictor $\hat{V}$ through additional supervised updates and use its estimate to augment each candidate plan's score. The selected policy checkpoint and $\hat{V}$ together initialize the finetuning stage.

\paragraph{Mixed-Control Fine-Tuning.} Starting from this initialization, we then fine-tune the policy by sampling episodes from the SA, MA, and MAU environments. SA episodes help retain the navigation behavior learned in Stage~1, while MA episodes develop the policy's ability to coordinate aircraft. To bridge the gap between these tasks, we also include MAU episodes, which give the policy experience navigating around traffic it does not control. We submit the checkpoint after 800 Stage~2 updates.

\paragraph{Calibration.} Alongside fine-tuning, we calibrate the probe and set the safety-mask margins to a 95\% upper confidence bound on the 99th-percentile error between the probe's forecasts and BlueSky's positions at lookaheads of 10--300\,s (App.~\ref{sec:probe}).

\section{Results}
\label{sec:results}
We evaluated the policy on the first 1,000 episodes of seed~42. A flight is \emph{clean} if it reaches its goal without a loss of separation, restricted-area entry, or sector exit. By this criterion, the submitted policy achieves 892 clean flights in SA (89.2\%), 9,951 in MA (99.51\%), and 5,291 in MAU (99.44\%) with sampled decoding. We observe no losses of separation in either multi-agent setting (Table~\ref{tab:submitted}). Switching to greedy decoding yields one fewer clean flight in SA (891 versus 892), while the MA results remain the same under both methods, with 9,951 clean flights and no observed losses of separation (see Appendix~\ref{app:results}). 

\begin{table}[h]
\centering
\small
\caption{Submitted-policy performance over 1000 seed-42 episodes in each environment (SA, MA, MAU). Metrics are for controlled aircraft only; no sector exits occurred.}
\label{tab:submitted}
\begin{tblr}{
  width   = \linewidth,
  colspec = {Q[l,m] X[c,m] X[c,m] X[c,m]},
  colsep  = 6pt,
  rowsep  = 2.5pt,
  row{1}  = {font=\bfseries},
  cell{2-3}{1}  = {bg=OwnC!15},
  cell{4-5}{1}  = {bg=ShapeC!15},
  cell{6-7}{1}  = {bg=ShapeC!18},
  cell{8}{1}    = {bg=FlagC!15},
  hline{1,Z}    = {-}{wd=0.8pt},
  hline{2}      = {-}{wd=0.5pt},
  hline{4,6,8}  = {-}{wd=0.4pt},
  hline{3,5,7}  = {-}{wd=0.3pt, fg=black!30, dash=dashed},
  vline{4}      = {-}{dotted, wd=0.4pt},
}
Metric & \SetCell{bg=green!25} \underline{SA} & \SetCell{bg=green!25} \underline{MA} & MAU \\
Goal [\%]       & $99.90 \pm 3.16$ & $99.75 \pm 4.99$ & $99.68 \pm 5.64$ \\
Clean flights & 892 \textbf{(89.2\%)} & 9951 \textbf{(99.51\%)} & 5291 \textbf{(99.44\%)} \\
Intrusions      & $0.12 \pm 0.35$  & $0.00 \pm 0.00$  & $0.00 \pm 0.00$ \\
Intrusion [s]   & $4.80 \pm 17.63$ & $0.00 \pm 0.00$  & $0.00 \pm 0.00$ \\
Area entries    & $0.00 \pm 0.04$  & $0.00 \pm 0.07$  & $0.00 \pm 0.07$ \\
Area time [s]   & $0.18 \pm 3.99$  & $0.28 \pm 5.86$  & $0.25 \pm 5.56$ \\
Flight time [s] & $1037.0 \pm 285.8$ & $954.4 \pm 299.4$ & $988.7 \pm 323.2$ \\
\end{tblr}
\end{table}

To assess the effect of multi-agent fine-tuning, we compared Stage~2 with its initialization checkpoint (Stage~1~\(+\,\hat V\)) under both decoding methods. In MA, fine-tuning raised the clean-flight rate from 99.31\% to 99.51\% with sampled decoding and from 99.04\% to 99.51\% with greedy decoding. After fine-tuning, we observed no losses of separation in MA under either method. In SA, the clean-flight rate remained at 89.2\% with sampled decoding and rises from 89.0\% to 89.1\% with greedy decoding (See App.~\ref{app:results}).

In terms of computational cost, planning took an average of 22~ms per SA decision and 129~ms per MA decision instant. At the 99th percentile, MA planning time reached 389~ms (App.~\ref{sec:time}).

\section{Conclusion and Future Work}
\label{sec:conclusion}
PARSEC is an agentic harness that pairs a learned transformer policy with a closed-form probe in a two-system \emph{propose, evaluate, then act} process. System~1 proposes maneuver plans, which System~2 evaluates against traffic and airspace restrictions before a plan is selected. PARSEC achieves $892$ clean flights out of $1{,}000$ in SA and $9{,}951$ out of $10{,}000$ in MA, with a 99th-percentile MA planning time under 4\% of the 10\,s decision interval.

Future work will use controlled ablations to assess each component’s contribution and repeated training runs to measure variability across seeds. Because safety performance is near saturation on this benchmark, a broader range of scenarios will help distinguish controllers by robustness and flight efficiency. Extending PARSEC beyond BlueSky to real-world operations will also require recalibrating forecast margins, testing under greater uncertainty about aircraft intent, and reducing worst-case runtime performance.

\printbibliography

\clearpage
\appendix

\section{The PARSEC Architecture}
\label{app:parsec-architecture}

\begin{figure}[H]
    \centering
    \begin{adjustbox}{
        max width=\textwidth,
        max totalheight=0.82\textheight
    }
        \input{figures/network-architecture}
    \end{adjustbox}
  \caption{The PARSEC architecture defines how the agent observes and interacts with the environment. It follows a ``propose, evaluate, act'' paradigm through a two-system process. System~1 proposes candidate routes over a 300 s horizon, each containing up to two legs. System~2 evaluates these routes by using an analytical probe to forward-simulate their future states. The probe outputs, together with longer-horizon information from a learned value predictor, augment the scorer. The scorer then produces a distribution over the candidate plans, from which the agent selects a plan either greedily or through stochastic sampling.}
    \label{fig:network-architecture}
\end{figure}

\clearpage

\section{Results} \label{app:results}

\begin{table}[h]
\centering
\small
\caption{First 1000 episodes of seed 42. Goal and clean rates are over all controlled flights. Flight time is mean $\pm$ std. In mixed control (MAU),
$k \sim \mathcal U\{1,\dots,8\}$ of the ten aircraft per episode are uncontrolled and fly direct to their
goals.}
\label{tab:full-results}
\resizebox{\textwidth}{!}{%
\begin{tblr}{
  colspec = {Q[l,m] Q[l,h] Q[r,h] Q[r,h] Q[r,h] Q[c,h]
             Q[r,h] Q[r,h] Q[r,h] Q[r,h] Q[r,h] Q[r,h]},
  colsep  = 3pt,
  rowsep  = 2pt,
  row{1-2} = {font=\bfseries},
  cell{8,15,22}{1} = {bg=PairC!15},
  hline{1,Z} = {-}{wd=0.8pt},
  hline{3}   = {-}{wd=0.5pt},
  hline{2} = {4-5}{wd=0.4pt},
  hline{2} = {7-8}{wd=0.4pt},
  hline{2} = {9-10}{wd=0.4pt},
  hline{2} = {11-12}{wd=0.4pt},
  hline{4,6,8,10,11,13,15,17,18,20,22} = {-}{wd=0.4pt},
  hline{5,7,9,12,14,16,19,21,23} = {2-Z}{wd=0.3pt, fg=black!30, dash=dashed},
}
  & & & \SetCell[c=2]{c} Clean & & &
  \SetCell[c=2]{c} Loss of separation & &
  \SetCell[c=2]{c} Restricted area & &
  \SetCell[c=2]{c} Sector exit & \\
Policy & Decoding & Goal [\%] & flights & [\%] & Flight time [s]
  & events & time [s] & events & time [s] & events & time [s] \\

\SetCell[c=12]{l,bg=OwnC!15}
  \emph{Single-agent, $1{,}000$ flights}
  & & & & & & & & & & & \\
\SetCell[r=2]{l,m} Stage 1
  & greedy  & 99.80 & 889 & 88.90 & $1137.21 \pm 344.70$
  & 0.1220 & 5.7180 & 0.0020 & 0.1800 & 0.0000 & 0.0000 \\
  & sampled & 99.90 & 892 & 89.20 & $1048.73 \pm 321.01$
  & 0.1190 & 4.9270 & 0.0020 & 0.1770 & 0.0000 & 0.0000 \\
\SetCell[r=2]{l,m} Stage 1 + $\hat V$
  & greedy  & 99.90 & 890 & 89.00 & $1125.32 \pm 339.99$
  & 0.1190 & 5.7100 & 0.0020 & 0.1770 & 0.0000 & 0.0000 \\
  & sampled & 99.90 & 892 & 89.20 & $1047.86 \pm 312.29$
  & 0.1160 & 4.8870 & 0.0020 & 0.1800 & 0.0000 & 0.0000 \\
\SetCell[r=2]{l,m} Stage 2 (submitted)
  & greedy  & 99.90 & 891 & 89.10 & $1039.76 \pm 287.91$
  & 0.1190 & 5.2690 & 0.0020 & 0.1810 & 0.0000 & 0.0000 \\
  & sampled & 99.90 & \textbf{892} & \textbf{89.20}
  & $1037.01 \pm 285.84$
  & 0.1160 & 4.7960 & 0.0020 & 0.1760 & 0.0000 & 0.0000 \\

\SetCell[c=12]{l,bg=OwnC!15}
  \emph{Multi-agent, $10\times1{,}000$ flights}
  & & & & & & & & & & & \\
\SetCell[r=2]{l,m} Stage 1
  & greedy  & 99.40 & 9907 & 99.07 & $1008.79 \pm 404.01$
  & 0.0010 & 0.0410 & 0.0037 & 0.3016 & 0.0000 & 0.0000 \\
  & sampled & 99.61 & 9936 & 99.36 & $947.07 \pm 338.69$
  & 0.0000 & 0.0000 & 0.0037 & 0.2857 & 0.0001 & 0.0049 \\
\SetCell[r=2]{l,m} Stage 1 + $\hat V$
  & greedy  & 99.39 & 9904 & 99.04 & $999.85 \pm 398.84$
  & 0.0012 & 0.0610 & 0.0038 & 0.3091 & 0.0000 & 0.0000 \\
  & sampled & 99.59 & 9931 & 99.31 & $949.93 \pm 343.82$
  & 0.0002 & 0.0002 & 0.0038 & 0.2809 & 0.0001 & 0.0135 \\
\SetCell[r=2]{l,m} Stage 2 (submitted)
  & greedy  & 99.75 & 9951 & 99.51 & $955.16 \pm 298.77$
  & 0.0000 & 0.0000 & 0.0037 & 0.2777 & 0.0000 & 0.0000 \\
  & sampled & 99.75 & \textbf{9951} & \textbf{99.51}
  & $954.41 \pm 299.38$
  & 0.0000 & 0.0000 & 0.0037 & 0.2774 & 0.0000 & 0.0000 \\

\SetCell[c=12]{l,bg=OwnC!15}
  \emph{Mixed control (MAU), $5{,}321$ controlled flights}
  & & & & & & & & & & & \\
\SetCell[r=2]{l,m} Stage 1
  & greedy  & 99.29 & 5260 & 98.85 & $1076.63 \pm 424.83$
  & 0.0019 & 0.0883 & 0.0036 & 0.2511 & 0.0000 & 0.0000 \\
  & sampled & 99.51 & 5281 & 99.25 & $994.76 \pm 367.19$
  & 0.0000 & 0.0000 & 0.0038 & 0.2494 & 0.0000 & 0.0000 \\
\SetCell[r=2]{l,m} Stage 1 + $\hat V$
  & greedy  & 99.42 & 5263 & 98.91 & $1062.14 \pm 414.75$
  & 0.0026 & 0.1524 & 0.0036 & 0.2565 & 0.0000 & 0.0000 \\
  & sampled & 99.59 & 5286 & 99.34 & $996.54 \pm 369.64$
  & 0.0000 & 0.0000 & 0.0038 & 0.2560 & 0.0000 & 0.0000 \\
\SetCell[r=2]{l,m} Stage 2 (submitted)
  & greedy  & 99.70 & 5292 & 99.45 & $993.86 \pm 330.63$
  & 0.0000 & 0.0000 & 0.0036 & 0.2518 & 0.0000 & 0.0000 \\
  & sampled & 99.68 & \textbf{5291} & \textbf{99.44}
  & $988.75 \pm 323.16$
  & 0.0000 & 0.0000 & 0.0036 & 0.2526 & 0.0000 & 0.0000 \\
\end{tblr}%
}
\end{table}

\clearpage

\section{Training Curves}
\begin{figure}[h]
    \centering
    \begin{adjustbox}{max width=\linewidth}
        \input{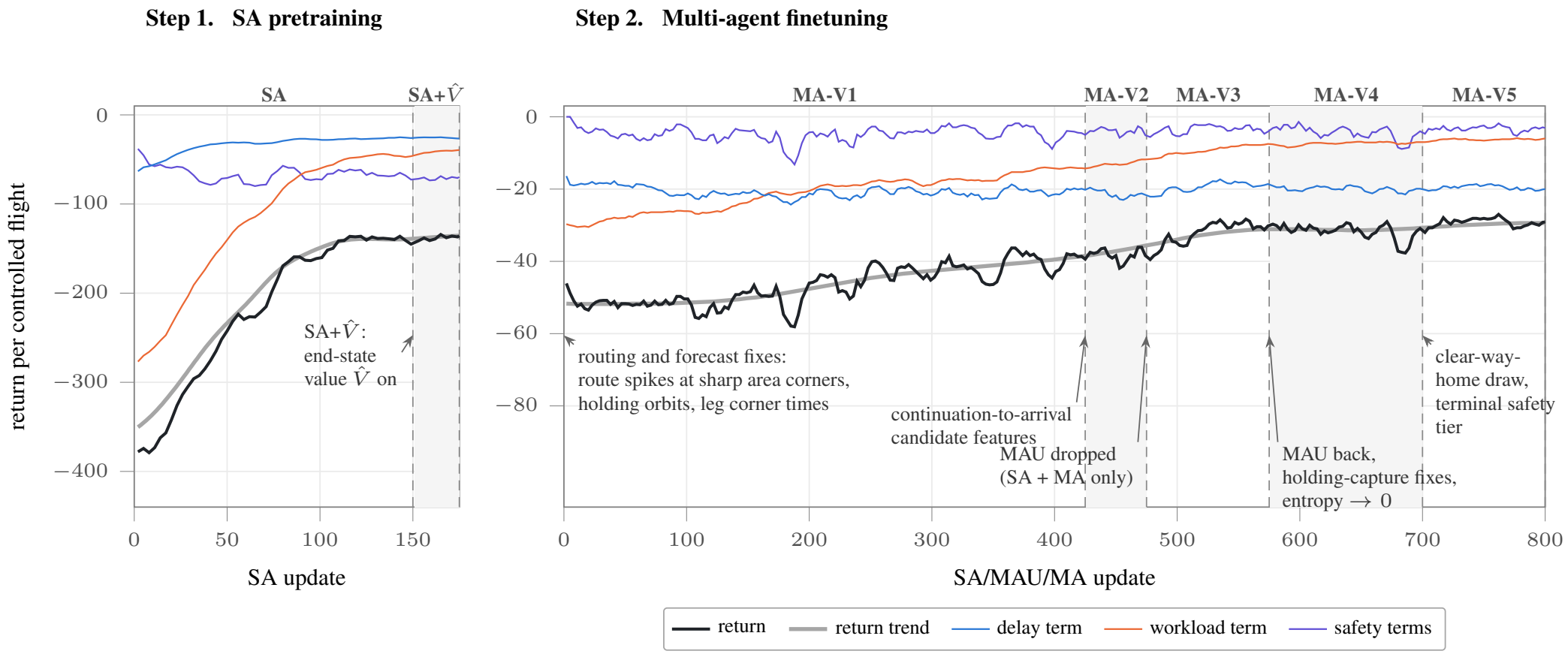}
    \end{adjustbox}

\caption{Training return of the submitted policy's lineage, per-agent. (1)~SA pretraining from scratch, then 25 updates with the end-state value $\hat V$ (v51-sa). The changes in return are mostly workload-related, with increases from $-277$ to $-46$. (2)~Multi-agent fine-tuning on a mix of SA, MA and MAU, over five harness updates. Phase~2 starts from the phase-1 weights; its higher return ($-52$ over its first 15 updates vs $-136$) comes from the mixed training regime which includes SA, MAU, and MA. Within phase~2 the return rises from $-52$ to $-29$, most these gains come from the workload term ($-30$ to $-6$). Safety terms stay relatively flat due to the router and safety mask.}

    \label{fig:training-curves}
\end{figure}

\section{Systems Perspectives}
\label{app:systems}

We examined the submitted controller from two systems perspectives. First, we measure its time to decision relative to the simulator's 10\,s decision interval, including the contribution of simulator overhead. We then assess reproducibility across platforms by comparing flight outcomes on two machines using the same code, checkpoints, seeds, and library versions.

\subsection{Time to Decision} \label{sec:time}
Table~\ref{tab:dt} reports the time per decision of the submitted controller, sampled on episodes 0--99 of seed 42. \emph{Decide} includes only the components related to the decision itself (probing and policy); \emph{end-to-end} also includes the simulator overhead.

\begin{table}[H]
\centering
\caption{Time to decision in ms over 100 episodes. Device: Apple M3 Pro, 18 GB RAM. On average
7.3 aircraft decide per instant in MA, and 3.9 controlled aircraft in MAU.}
\label{tab:dt}
\small
\begin{tblr}{
  colspec  = {Q[c,m] Q[l,m] *{5}{Q[r,m]}},
  colsep   = 3.5pt,
  rowsep   = 1.5pt,
  row{1-2} = {font=\bfseries},
  cell{3}{1} = {bg=SAC!15},
  cell{5}{1} = {bg=MAC!15},
  cell{7}{1} = {bg=FlagC!15},
  hline{1,Z}   = {-}{wd=0.8pt},
  hline{3}     = {-}{wd=0.5pt},
  hline{2}     = {4-6}{wd=0.3pt, leftpos=-0.6, rightpos=-0.6, endpos},
  hline{5,7}   = {-}{wd=0.4pt},
  hline{4,6,8} = {2-Z}{wd=0.3pt, fg=black!30, dash=dashed},
}
\SetCell[r=2]{c,m} Track & \SetCell[r=2]{l,m} Stage & \SetCell[r=2]{c,m} mean
  & \SetCell[c=3]{c} percentile & & & \SetCell[r=2]{c,m} max \\
& & & p50 & p95 & p99 & \\
\SetCell[r=2]{c,m} SA  & decide     & 14.4 & 12.7 & 15.2 & 91.7 & 293 \\
                       & end-to-end & 21.6 & 19.6 & 24.9 & 95.8 & 298 \\
\SetCell[r=2]{c,m} MA  & decide     & 119  & 137  & 232  & 382  & 723 \\
                       & end-to-end & 129  & 149  & 238  & 389  & 734 \\
\SetCell[r=2]{c,m} MAU & decide     & 66.7 & 48.6 & 154  & 342  & 891 \\
                       & end-to-end & 76.1 & 58.7 & 166  & 349  & 902 \\
\end{tblr}
\end{table}

\subsection{Reproducibility across Platforms}

Table~\ref{tab:platforms} evaluates the submitted policy on two machines using identical code, checkpoints, seeds, and library versions (Python 3.12, NumPy 2.2.6, PyTorch 2.12, Numba 0.68, and SciPy 1.17). The results show that different machines can produce different trajectories because architecture-specific arm64 and x86\_64 kernels introduce extremely small floating-point differences. These differences matter in coordination-sensitive situations, where they can break a near-tie between candidate plans and alter the selected joint action. Once the aircraft take a different action, their trajectories can diverge for the remainder of the episode, even though the underlying numerical discrepancy is negligible.

\newcommand{\tbd}{--}

\begin{table}[h]
\centering
\footnotesize
\caption{The submitted policy on two machines, over 1000 seed-42
episodes, controlled aircraft only (mean $\pm$ std). Sampled is the submitted decoding; greedy flies the highest-scoring
plan. Mac: Apple M3 Pro (arm64), macOS 27.2. Linux: AMD Threadripper PRO 7955WX (x86\_64), Ubuntu 22.04. Underlines mark the best reported
value in each row, including ties.}
\label{tab:platforms}
\begin{tblr}{
  colspec = {Q[c,m] l *{4}{Q[c,m]}},
  colsep = 4pt,
  rowsep = 1.5pt,
  row{1-2} = {font=\bfseries},
  cell{3}{1}  = {r=7}{c,m,bg=OwnC!15},
  cell{10}{1} = {r=7}{c,m,bg=ShapeC!15},
  cell{17}{1} = {r=7}{c,m,bg=FlagC!15},
  hline{1,Z} = {-}{wd=0.8pt},
  hline{3}   = {-}{wd=0.5pt},
  hline{2} = {3-4}{wd=0.4pt,leftpos=-0.5,rightpos=-0.5},
  hline{2} = {5-6}{wd=0.4pt,leftpos=-0.5,rightpos=-0.5},
  hline{10,17} = {-}{wd=0.4pt},
  hline{4-9,11-16,18-23} = {2-6}{wd=0.3pt, fg=black!30, dash=dashed},
}
\SetCell[r=2]{c,m} Track & \SetCell[r=2]{l,m} Metric
  & \SetCell[c=2]{c} Sampled (submitted) &
  & \SetCell[c=2]{c} Greedy & \\
  & & Mac & Linux & Mac & Linux \\

SA & Goal [\%]
   & $\underline{99.90} \pm 3.16$ & $\underline{99.90} \pm 3.16$
   & $\underline{99.90} \pm 3.16$ & $\underline{99.90} \pm 3.16$ \\
   & Clean flights
   & \underline{892 (89.2\%)} & \underline{892 (89.2\%)}
   & 891 (89.1\%) & 891 (89.1\%) \\
   & Intrusions
   & $\underline{0.12} \pm 0.35$ & $\underline{0.12} \pm 0.36$
   & $\underline{0.12} \pm 0.36$ & $\underline{0.12} \pm 0.36$ \\
   & Intrusion [s]
   & $\underline{4.80} \pm 17.63$ & $4.86 \pm 17.52$
   & $5.27 \pm 23.02$ & $5.27 \pm 23.02$ \\
   & Area entries
   & $\underline{0.00} \pm 0.04$ & $\underline{0.00} \pm 0.04$
   & $\underline{0.00} \pm 0.04$ & $\underline{0.00} \pm 0.04$ \\
   & Area time [s]
   & $\underline{0.18} \pm 3.99$ & $\underline{0.18} \pm 4.07$
   & $\underline{0.18} \pm 4.12$ & $\underline{0.18} \pm 4.12$ \\
   & Flight time [s]
   & $\underline{1037.0} \pm 285.8$ & $1037.4 \pm 280.4$
   & $1039.5 \pm 288.1$ & $1039.8 \pm 287.9$ \\

MA & Goal [\%]
   & $\underline{99.75} \pm 4.99$ & $99.74 \pm 5.09$
   & $\underline{99.75} \pm 4.99$ & $\underline{99.75} \pm 4.99$ \\
   & Clean flights
   & \underline{9951 (99.51\%)} & 9950 (99.50\%)
   & \underline{9951 (99.51\%)} & \underline{9951 (99.51\%)} \\
   & Intrusions
   & $\underline{0.00} \pm 0.00$ & $\underline{0.00} \pm 0.00$
   & $\underline{0.00} \pm 0.00$ & $\underline{0.00} \pm 0.00$ \\
   & Intrusion [s]
   & $\underline{0.00} \pm 0.00$ & $\underline{0.00} \pm 0.00$
   & $\underline{0.00} \pm 0.00$ & $\underline{0.00} \pm 0.00$ \\
   & Area entries
   & $\underline{0.00} \pm 0.07$ & $\underline{0.00} \pm 0.07$
   & $\underline{0.00} \pm 0.07$ & $\underline{0.00} \pm 0.07$ \\
   & Area time [s]
   & $\underline{0.28} \pm 5.86$ & $\underline{0.28} \pm 5.93$
   & $\underline{0.28} \pm 5.87$ & $\underline{0.28} \pm 5.87$ \\
   & Flight time [s]
   & $954.4 \pm 299.4$ & $\underline{953.2} \pm 297.0$
   & $954.5 \pm 297.9$ & $955.2 \pm 298.8$ \\

MAU & Goal [\%]
    & $\underline{99.70} \pm 5.48$ & $99.68 \pm 5.64$
    & $99.68 \pm 5.64$ & $\underline{99.70} \pm 5.48$ \\
    & Clean flights
    & \underline{5292 (99.45\%)} & 5291 (99.44\%)
    & 5291 (99.44\%) & \underline{5292 (99.45\%)} \\
    & Intrusions
    & $\underline{0.00} \pm 0.00$ & $\underline{0.00} \pm 0.00$
    & $\underline{0.00} \pm 0.00$ & $\underline{0.00} \pm 0.00$ \\
    & Intrusion [s]
    & $\underline{0.00} \pm 0.00$ & $\underline{0.00} \pm 0.00$
    & $\underline{0.00} \pm 0.00$ & $\underline{0.00} \pm 0.00$ \\
    & Area entries
    & $\underline{0.00} \pm 0.07$ & $\underline{0.00} \pm 0.07$
    & $\underline{0.00} \pm 0.07$ & $\underline{0.00} \pm 0.07$ \\
    & Area time [s]
    & $\underline{0.25} \pm 5.53$ & $\underline{0.25} \pm 5.56$
    & $\underline{0.25} \pm 5.57$ & $\underline{0.25} \pm 5.57$ \\
    & Flight time [s]
    & $991.0 \pm 325.9$ & $\underline{988.7} \pm 323.2$
    & $994.4 \pm 330.2$ & $993.9 \pm 330.6$ \\
\end{tblr}
\end{table}

\section{Computations}

\label{sec:probe}

This section describes how the probe forecasts candidate trajectories and checks them against traffic and airspace restrictions. We first describe straight flight, speed changes, and coordinated turns, then show how direct-to guidance uses these segments to follow a route and determine arrival time. We next describe how the probe computes aircraft separation, accounts for chord approximation error, and calibrates safety margins against simulator forecast errors. Finally, we describe how it checks restricted areas and sector boundaries.


We use a local Mercator projection centered on the scenario. A position $\mathbf p=(x,y)$ gives the eastward and northward coordinates in nautical miles. In this frame, constant-heading courses are straight lines. Heading $\psi$ is measured clockwise from north, so the unit direction vector is $\mathbf u(\psi)=(\sin\psi,\cos\psi)$. Throughout this section, $t$ denotes the time elapsed since the start of the current segment.

\subsection{Straight Flight and Speed Changes}
On a straight leg starting at $\mathbf p_0$ with heading $\psi_0$, the
position is $\mathbf p(t)=\mathbf p_0+s(t)\mathbf u(\psi_0)$, where
$s(t)$ is the distance flown. At constant speed $V_0$, $s(t)=V_0t$.
To change from $V_0$ to $V_1$, the aircraft accelerates at a constant signed rate $a$ until time $T=(V_1-V_0)/a$. A negative value of $a$ corresponds to deceleration.
The speed and distance are
\begin{align}
    V(t) &=
    \begin{cases}
        V_0+at, & 0\le t\le T,\\
        V_1,    & t>T,
    \end{cases}
    \\
    s(t) &=
    \begin{cases}
        V_0t+\tfrac12 at^2, & 0\le t\le T,\\
        V_0T+\tfrac12 aT^2+V_1(t-T), & t>T.
    \end{cases}
\end{align}
\subsection{Turns}
Let $\phi$ be the bank-angle magnitude, $g$ the gravitational
acceleration, and $\sigma=+1$ for a right turn or $-1$ for a left turn.
In a coordinated turn, the heading changes at rate
$\dot\psi=\sigma g\tan\phi/V(t)$. At constant speed $V$, the turn is a
circular arc with angular speed $\omega=g\tan\phi/V$ and radius
$R=V/\omega$. From $(x_0,y_0)$, its heading and position are
\begin{equation}
      \begin{aligned}
    \psi(t) &= \psi_0+\sigma\omega t,\\
    x(t) &= x_0+\sigma R\bigl(\cos\psi_0-\cos\psi(t)\bigr),\\
    y(t) &= y_0+\sigma R\bigl(\sin\psi(t)-\sin\psi_0\bigr).
  \end{aligned}
\end{equation}
To match the simulator, the probe applies a half-step heading lead at
turn initiation. For a constant-speed turn, this advances the heading
by $\omega\Delta t_{\mathrm{sim}}/2$ in the turn direction, up to the
commanded heading. Here $\Delta t_{\mathrm{sim}}$ is the simulator time
step and $\psi_0$ is the heading after the lead.

If speed changes during a turn, the turn rate changes with it.
Integrating the heading rate while $V(t)=V_0+at$ gives
\begin{equation}
      \psi(t)=\psi_0+
  \frac{\sigma g\tan\phi}{a}
  \ln\!\left(\frac{V_0+at}{V_0}\right).
\end{equation}
If the aircraft reaches its target speed first, it completes the turn on a circular arc.
If it reaches the commanded heading first, it continues the speed change
on a straight leg.

\subsection{Direct-to Guidance and Arrival}
Direct-to guidance follows a shortest route on the visibility graph $G$ from the aircraft's current position to its destination through a sequence of waypoints. The destination is the goal $\mathbf g$ unless the goal lies inside a restricted area. In that case, the destination is the nearest free point on the capture circle, or a holding point if the entire circle lies inside the restricted area.

Let $\mathbf w=(w_x,w_y)$ denote the next waypoint on the route in east and north coordinates, and let $(x_e,y_e)$ denote the predicted position at the end of the turn. To align the subsequent straight leg with $\mathbf w$, the heading must satisfy
\begin{equation}
  \psi^\ast = \operatorname{atan2}(w_x-x_e,\,w_y-y_e).
\end{equation}

The guidance updates the heading at each decision instant and holds it until the next decision is prompted. At each intermediate waypoint, the aircraft makes a fly-by turn along an arc of the current turn radius, beginning where the arc is tangent to the inbound leg and ending where it is tangent to the outbound leg. If the straight path to the destination is clear, the aircraft follows that path directly, with $\mathbf w$ equal to the destination. The arrival time $t_{\mathrm{arr}}$ is the first time the aircraft comes within the capture radius $r_c$ of the destination.

\subsection{Aircraft Separation}
For two aircraft on the same sampling interval, let $\mathbf r$ be
their relative position at the start of the interval and $\mathbf w$
their relative velocity along the chords. At elapsed time $\tau$, their
squared separation is
\begin{equation}
      d^2(\tau)=\|\mathbf r+\tau\mathbf w\|^2,
  \qquad 0\le\tau\le\Delta t.
\end{equation}
The minimum of this quadratic gives the closest approach. Solving
$d^2(\tau)<R_{\mathrm{PZ}}^2$ gives the time spent in loss of separation
on the interval, where $R_{\mathrm{PZ}}=5$\,NM. An entry into this
region counts as one event. A loss that continues across several
intervals accumulates duration without counting a new entry at each
sample.

\subsection{Safety Margins}
The probe scores separation losses at $5$\,NM. For the safety check,
it expands that radius to account for forecast error and the use of
straight chords. For a constant-speed turn, the largest gap between
the arc and its chord occurs at the midpoint. Its size is bounded by
\begin{equation}
      R\!\left(1-\cos\frac{V\Delta t}{2R}\right)
  \le \frac{V^2\Delta t^2}{8R}
  = \frac{g\tan\phi\,\Delta t^2}{8}
  \equiv e.
\end{equation}
The last equality uses $V^2/R=g\tan\phi$. The probe uses $e$ as the
chord allowance for each aircraft. On a chord ending at forecast lead
time $t_k=(k+1)\Delta t$, the safety radius is therefore
\[
  \rho_k=R_{\mathrm{PZ}}+m_\kappa(t_k)+2e.
\]
Here $m_\kappa$ measures error in the predicted relative position.
The probe uses $m_{\mathrm{pair}}$ when the other aircraft is controlled
and $m_{\mathrm{other}}$ when it is uncontrolled.

\subsection{Calibration}
The margins are calibrated by comparing predicted aircraft positions with those obtained from the simulator at lead times of $10,20,\ldots,300$\,s. At each lead time,
the probe uses a 95\% upper confidence bound on the 99th percentile
of the observed error. A third margin, $m_{\mathrm{own}}$, is calibrated
in the same way using the controlled aircraft's own position error.
Each margin starts at zero, is constrained to be nondecreasing, and
is linearly interpolated between lead times.

\subsection{Restricted Areas and Sector Boundaries}
Intersections between a chord and polygon edges determine when an
aircraft enters or leaves a restricted area or the sector. For the
restricted-area safety check, let $\delta_k$ be the minimum distance
from chord $k$ to the area's boundary. A held-heading leg requires
$\delta_k\ge m_{\mathrm{own}}(t_k)+e$. A direct-to leg requires
$\delta_k\ge m_{\mathrm{own}}(\Delta t)+e$, since its heading is
recomputed every decision interval.

\end{document}